\documentclass{article}

\usepackage{arxiv}

\usepackage[utf8]{inputenc} 
\usepackage[T1]{fontenc}    
\usepackage{hyperref}       
\usepackage{url}            
\usepackage{booktabs}       
\usepackage{amsfonts}       
\usepackage{nicefrac}       
\usepackage{microtype}      
\usepackage{lipsum}		
\usepackage{graphicx}
\usepackage{natbib}
\usepackage{doi}

\usepackage{subcaption}
\usepackage{amsmath}
\usepackage{multirow}
\usepackage{placeins}
\usepackage{graphicx}
\usepackage{float}
\usepackage{todonotes}
\usepackage{arydshln}

\newcommand{\orcid}[1]{%
  \href{https://orcid.org/#1}{%
    \includegraphics[height=1.6ex]{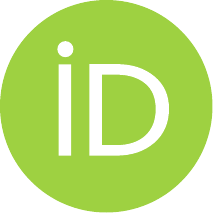}%
  }%
}

\title{AIDetx2: Lightweight and Explainable Detection of AI-Generated Text}

\author{%
\begin{minipage}{0.95\textwidth}
\centering
Diogo M. Silva\orcid{0009-0004-6636-9350} $^{1,*}$, Armando J. Pinho\orcid{0000-0002-9164-0016}$^{1,2,3}$,
and Diogo Pratas\orcid{0000-0003-1176-552X}$^{1,2,3,4,*}$
\end{minipage}
\\[0.5em]
{\small\begin{minipage}{\linewidth}\begin{center}
\begin{tabular}{ccc}
$^1$DETI - Department of Electronics, Telecommunications and Informatics,\\ University of Aveiro, 3810-193 Aveiro, Portugal \\
$^2$IEETA - Institute of Electronics and Informatics Engineering of Aveiro, and\\
$^3$LASI - Intelligent Systems Associate Laboratory, and \\
$^4$DoV - Department of Virology, University of Helsinki, 00014 Helsinki, Finland\\
$^*$Corresponding authors: diogo.manuel@ua.pt and pratas@ua.pt\\
\end{tabular}
\end{center}\end{minipage}}
}

\date{}

\renewcommand{\shorttitle}{AIDetx2: Lightweight and Explainable Detection of AI-Generated Text}

\hypersetup{
pdftitle={AIDetx2: Lightweight and Explainable Detection of AI-Generated Text},
pdfsubject={AIDetX2},
pdfauthor={Diogo Silva, Armando J. Pinho, Diogo Pratas},
pdfkeywords={AI-Generated text, Machine Learning, Deep Learning, Algorithmic Information Theory},
}

\begin{document}
\maketitle
\begin{abstract}
The evolution of Large Language Models (LLMs) has made it increasingly
difficult to distinguish human-written from AI-generated text, raising
concerns about the spread of misinformation and fake news and about academic
and scientific integrity. To address these problems, this work presents
AIDetx2, an AI-text detection framework addressing three tasks: binary
detection of human-written and AI-generated text, attribution of AI-generated
text to the LLM that produced it, and localization of hybrid texts that mix
human and AI segments through a sliding window. We built a diverse dataset of
923{,}162 samples, with texts from multiple themes and types generated by five
open-weight LLMs, and used it to compare lightweight machine learning
classifiers over handcrafted features with a fine-tuned BERT model as a deep
learning alternative. The deep learning model achieved a higher Area Under the
Precision-Recall Curve (AUPRC) in both tasks, 0.948 for binary detection and
0.929 for attribution, against 0.931 and 0.907 for the machine learning models, but at a much higher computational cost. The machine learning models are lightweight and expose the features behind each prediction, supporting explainable AI. Hybrid-text localization was only partly reliable, depending on the model and the type of transition. These findings indicate that reliable AI-text detection remains challenging, regardless of the classification approach, and as LLMs continue evolving, the detection tools need to adapt to those advancements. Beyond technical contributions, this work raises questions about the characteristics that distinguish human writing and how writing practices may change as LLMs become increasingly integrated into them.(\url{https://aidetx2.github.io}).
\end{abstract}


\section{Introduction}
\label{sec:intro}

The rapid development of LLMs has significantly changed the way written content is produced. Tools such as ChatGPT and Claude can generate coherent and contextually appropriate text, often making it difficult to distinguish between machine-generated and human-written content. While these tools offer considerable opportunities, they also raise concerns regarding content authenticity, digital integrity and transparency, particularly in contexts such as education, journalism and scientific publishing, where the origin of a text matters.

Understanding the differences between human-written and AI-generated text has
therefore become increasingly relevant. The widespread use of LLMs for
writing, editing and paraphrasing also raises the question of which characteristics distinguish human writing from machine-generated text, and
whether human writing is itself being influenced by these models. Investigating these differences is important not only for building reliable
detection tools, but also for understanding the properties associated with each type of text.

Existing detectors, however, face several limitations. Most focus on binary
classification and offer little support for hybrid documents or for
identifying the generating LLM, and the best-performing deep learning
approaches are computationally expensive and hard to interpret, while
lightweight alternatives tend to degrade on newer generators.

This work presents AIDetx2, a substantial extension of the compression-based AIDetx tool
\cite{almeida2024aidetxcompressionbasedmethodidentification}, designed to
provide lightweight and explainable AI-text detection. Here, explainability means that each prediction can be traced to the values of a small set of human-readable features.
The framework addresses three tasks: (i) binary detection of human-written and AI-generated text; (ii) attribution of an AI-generated text to the LLM that produced it; and (iii) detection and localization of hybrid texts, in which human-written and
AI-generated segments are mixed. To support these tasks, a large and diverse dataset of human-written and AI-generated English texts was built, and a comparison between two approaches: traditional machine learning classifiers over handcrafted features, and a fine-tuned BERT model as a deep learning alternative. Both are combined with a sliding-window procedure to analyze local segments of a document.

The main contributions of this paper are:
\begin{itemize}
  \item A diverse dataset of human-written and AI-generated samples, spanning
  several themes, topics and generating LLMs, publicly released.
  \item A framework combining machine learning and deep learning models for AI-text detection, LLM attribution and hybrid-text localization.
  \item A comparison of both approaches in terms of predictive
  performance and computational cost, together with an analysis of sliding-window size and stride.
  \item An open-source web application and Command-Line Interface (CLI), providing visualization of results, model inspection, model training, and others.
\end{itemize}


\section{State of the Art}
\label{sec:stateofart}

Building an AI-text detection tool requires understanding how human-written
and AI-generated texts differ, which methods have been proposed to exploit
those differences, and what tools are currently available. Stylometric
analysis, long used for authorship attribution \cite{10.1145/3132039}, has been adapted to separate human from machine-generated text
\cite{PRZYSTALSKI202612900,style1}. LLMs tend to reproduce patterns learned
from their training data, which constrains their output to statistically
probable constructions and results in more predictable word choices and structure, as well as reduced lexical diversity, whereas human
writers show greater variability and produce unexpected phrasings
\cite{psycholinguistic}. Paraphrasing alters these surface-level features while preserving meaning, which can hide or accentuate the markers that detectors rely on \cite{becker2023paraphrasedetectionhumanvs}.

These differences are the signals that detectors exploit. This section reviews
the existing approaches by paradigm: compression-based methods, feature-based
machine learning and deep learning, together with the main commercial and
open-source tools, followed by approaches that go beyond binary detection,
namely LLM attribution and hybrid-text localization.

\subsection{Compression-Based Approaches}

Text can be viewed as a sequence of symbols with statistical regularities, and
data compression exploits these properties by predicting each symbol as
accurately as possible so that it can be encoded with fewer bits
\cite{sayood2017introduction}. An order-$k$ Finite Context Model (FCM)
\cite{bell1990text} does this by estimating the probability of the next symbol
from the $k$ preceding ones (the context). In this work, the estimator includes a smoothing parameter $\alpha$ \cite{5967637}, which is added to every count so that symbols not yet seen in a context still receive a non-zero probability. The probability of a symbol following a context of length $k$ is then estimated by

\begin{equation}
P(x_i | x_{i-1}, \ldots, x_{i-k}) =
\frac{N(x_{i-1}, \ldots, x_{i-k}, x_i) + \alpha}
{\sum_{j \in \Sigma} N(x_{i-1}, \ldots, x_{i-k}, j) + \alpha|\Sigma|},
\end{equation}

\noindent
where $N(\cdot)$ counts how many times a sequence has been observed, $\Sigma$
is the alphabet and $|\Sigma|$ its size. The better a model predicts a text,
the fewer bits are needed to encode it, which is the basis of compression-based classification. Higher orders capture longer patterns, but the number of
contexts grows exponentially with $k$, requiring more data and memory.

FCMs are not specific to text: they have been used to compress DNA
\cite{fcmdna}, protein sequences \cite{proteinfcm}, and microarray images \cite{lossless}, and have supported ECG-based biometric identification \cite{bras2015ecg}. Compression has also been used directly as a text classification tool, for example in authorship attribution \cite{article}, language identification \cite{Benedetto_2002}, spam filtering and tweet classification \cite{7893212,10.1145/2064448.2064473}, and to detect insomnia from clinical notes \cite{afonso2025combining}.

Motivated by the many applications of compression techniques, AIDetx \cite{almeida2024aidetxcompressionbasedmethodidentification} was introduced as a lightweight compression-based tool for distinguishing between human-written and AI-generated text. AIDetx builds a compression model for each class (human and AI) by compressing files that represent that class, and this compression process serves as the training phase for each class's model. When classifying a new text, AIDetx compresses it using both models and assigns it to the class whose model achieves the higher compression ratio, that is, the model that encodes the text most efficiently using the fewest bits.

AIDetx was evaluated on HC3 \cite{hc3}, which contains questions answered by both humans and ChatGPT, and on a larger AI-Human text dataset. It achieved an accuracy of 0.9757 and an F1-score of 0.9752 on HC3, and 0.9963 on both metrics on the larger dataset. Training and classification were lightweight and ran on a single CPU, without GPU acceleration.

Despite these results, AIDetx has several limitations. Both datasets used are relatively small, so its robustness and generalization on larger and more diverse data remain untested. Some limitations are inherent to FCMs, which rely on fixed-length contexts and frequency-based estimates and therefore cannot reliably capture long-range dependencies or semantic patterns. Furthermore, the tool lacks an interface for user interaction, which limits its applicability in real-world scenarios. These limitations motivate AIDetx2, which preserves the lightweight, CPU-only nature of the original while complementing the FCM with a feature-based classification pipeline and extending the functionality to LLM attribution, hybrid-text detection and interactive use.

\subsection{Traditional Machine Learning Approaches}

Traditional machine learning approaches frame detection as a supervised classification task. The texts need to be converted into a feature representation, from which the classifier learns discriminative patterns between the data. The selected feature set directly impacts the classifier's performance \cite{CAI201870}, with some works using basic representations such as TF-IDF \cite{10137767} and others adopting feature sets that capture different syntactic, structural and lexical characteristics, among others \cite{frohling2021feature}.

Several classifiers have been applied to AI-text detection: Gaggar et
al.~\cite{gaggar2023machinegeneratedtextdetectionusing} used Support Vector Machine (SVM) over TF-IDF features, and Uchendu et al.~\cite{Uchendu2020AuthorshipAF} compared SVM, Random Forest and Naive Bayes on stylometric and linguistic features. Other works compare classifiers across feature representations \cite{10137767,distinguishinghumangeneratedtext}.

These approaches are lightweight and, in many cases, interpretable, but their performance depends heavily on feature design and tends to degrade under domain shift or when facing newer generators. As no single classifier is universally best, AIDetx2 evaluates five classifiers from different paradigms over a compact set of handcrafted features.

\subsection{Deep Learning Approaches}

Deep learning approaches learn discriminative representations directly from text, instead of relying on handcrafted features. The application of deep learning architectures has been studied for application in the AI-text detection task, with architectures such as CNNs, LSTMs, and BiLSTMs being explored \cite{computers13100264}. Other studies explored Transformer-based architectures, such as BERT \cite{bert}, which leverage contextual representations to distinguish between human-written and AI-generated text \cite{Hashmi202444462}. The performance of such approaches depends on the dataset used for training, the diversity of LLMs it contains and the evaluation methodology. 

These detectors also have important drawbacks. They require substantial computational resources for training and inference, typically including GPUs, and large amounts of carefully prepared data \cite{challengesdl}. Their decisions are difficult to explain, which limits debugging and trust, and complicates compliance with explainability requirements. Finally, like feature-based and compression-based detectors, they remain vulnerable to
paraphrasing \cite{krishna2023paraphrasingevadesdetectorsaigenerated}, which
alters surface-level patterns while preserving meaning.

Most publicly available tools, such as GPTZero \cite{gptzero}, Originality.ai \cite{originalityai} and ZeroGPT \cite{zerogpt}, are proprietary systems that typically rely on Transformer-based architectures. They perform well on unmodified AI text, but their performance can deteriorate when the text is paraphrased or edited \cite{Weber_Wulff_2023}. Several can flag mixed content, but they rarely attribute a text to the LLM that generated it, disclose little about their models and training data, and restrict advanced features to paid plans, which hinders reproducibility and independent evaluation.

Given the cost and limited interpretability of deep learning and the closed nature of these tools, we compare a fine-tuned BERT model against lightweight
feature-based classifiers within AIDetx2, evaluating the trade-off between
predictive performance, computational cost and interpretability.

\subsection{Beyond binary detection: attribution and hybrid texts}

Most detectors focus on binary classification between human-written and AI-generated text, leaving LLM attribution and hybrid-text detection largely
unexplored, although both are relevant for a practical detection tool. LLM
attribution, which consists of identifying which LLM generated a text, has been
addressed in a few studies \cite{Uchendu2020AuthorshipAF,wang2024m4gtbench}.

Hybrid-text detection consists of identifying texts that mix human-written and AI-generated segments, typically through editing or paraphrasing. Binary detectors can only assign one label to such a document, which at best reflects its dominant content \cite{zeng2023automaticboundarydetectionhumanai}, so locating the boundaries between segments has become a task of its own, and one that is also hard for human readers \cite{humandetecthybrid}. Proposed approaches include sliding windows that classify fixed-size chunks independently \cite{kushnareva2024aigeneratedtextboundarydetection} and sentence-level classifiers built on token-probability features extracted from LLMs \cite{wang2023seqx}. Commercial tools also highlight individual segments, but disclose little about how they do so, which limits reproducibility and interpretability.

Among the reviewed tools, none combines binary detection, LLM attribution and hybrid-text detection while preserving explainability. AIDetx2 aims to fill
this gap, covering all three tasks in a single framework.


\section{Methodology}
\label{sec:methodology}

\subsection{Dataset}
\label{subsec:dataset}

Datasets play a fundamental role in the development of AI-text detection tools, as the effectiveness, robustness and generalization capability of a detector are directly related to the composition of its training data. Several datasets are publicly available: HC3 \cite{hc3} consists of human and LLM responses to the same questions; CHEAT \cite{cheat} focuses on academic writing, and M4 \cite{wang-etal-2024-m4} includes outputs from multiple LLMs across diverse domains and languages. However, they share several limitations, namely limited diversity of LLMs, domains and languages, and a lack of temporal relevance, since they become outdated as new LLMs are released.

These limitations motivate the construction of a new dataset to train our
models. We aimed for diversity in domains and generating LLMs, and followed
good dataset construction practices, including the Findability, Accessibility,
Interoperability and Reuse (FAIR) principles. The dataset has two parts,
human-written and AI-generated texts, each with its own collection
pipeline.

The human-written corpus aims to capture the characteristics of different forms of writing across several themes, all of English language. It includes news articles from Kaggle datasets, comprising BBC news from 2005 and a web crawl of various news outlets from 2016; scientific articles from arXiv \cite{arxiv}; and books from Project Gutenberg \cite{projectgutenberg} and Open Library \cite{openlibrary}. To avoid contamination with AI-generated content, only texts published in 2017 or earlier were used, an era when LLMs were not advanced or predominant in written content. The human texts were collected in November 2025. A preprocessing pipeline removed content that could bias the models, such as boilerplate, duplicates and non-English text, and long documents were split into blocks of about 1{,}000 words to ensure consistency across sources.

The AI-generated corpus was constructed to provide a representative sample of
different text types produced by a diverse set of open-weight LLMs from
different providers and families: gpt-oss~20B
\cite{openai2025gptoss120bgptoss20bmodel}, DeepSeek-R1-Distill-Qwen~14B
\cite{deepseekai2025deepseekr1incentivizingreasoningcapability}, Mistral~7B
Instruct \cite{mistral7b}, Mistral Nemo~12B \cite{mistral_nemo} and
Llama~3.1~8B \cite{llama}. Open-weight models were chosen so that the whole
pipeline can be reproduced on modest hardware. The texts were generated between November 2025 and February 2026 using the model versions available at that time, so the dataset reflects the LLMs available up to that period and does not cover later models.

A set of 19 prompt templates, covering different text types such as stories,
articles, essays, reports, news and social media posts, was combined with
approximately 200 topics to generate complete English documents end-to-end,
simulating real-world usage. The prompts avoid any reference to AI, LLMs or
text generation, which could introduce artificial cues, and every prompt--topic
pair was submitted to all five models, so that differences between outputs can
be attributed to the model. The process was fully automated, and outputs were
stored without manual modification. Automatic checks rejected and regenerated
texts that were too short or excessively repetitive. Generation continued until
each model contributed roughly the same volume of text (about 500~MB), so the
number of samples per model varies with output length. Table~\ref{tab:dataset_statistics} summarizes the composition of the dataset,
and Table~\ref{tab:ai_model_distribution} shows how the AI-generated samples
are distributed across the five LLMs.

\begin{table}[H]
    \centering
    \begin{minipage}[t]{0.52\textwidth}
        \centering
        \caption{Composition of the final dataset.}
        \label{tab:dataset_statistics}
        \small
        \begin{tabular}{lrrr}
            \toprule
            \textbf{Component} & \textbf{Samples} & \textbf{Size} & \textbf{Compressed Size} \\
            \midrule
            Human-written & 557{,}735 & 2.44\,GB & 0.82\,GB \\
            AI-generated  & 365{,}427 & 2.39\,GB & 0.76\,GB \\
            \midrule
            \textbf{Total} & \textbf{923{,}162} & \textbf{4.83\,GB} & \textbf{1.58\,GB} \\
            \bottomrule
        \end{tabular}
    \end{minipage}
    \hfill
    \begin{minipage}[t]{0.44\textwidth}
        \centering
        \caption{AI-generated samples by LLM.}
        \label{tab:ai_model_distribution}
        \small
        \begin{tabular}{lrr}
            \toprule
            \textbf{LLM} & \textbf{Samples} & \textbf{Prop.} \\
            \midrule
            gpt-oss      & 69{,}988  & 19.15\% \\
            DeepSeek     & 102{,}875 & 28.15\% \\
            Llama 3.1    & 61{,}460  & 16.82\% \\
            Mistral 7B   & 75{,}351  & 20.62\% \\
            Mistral Nemo & 55{,}753  & 15.26\% \\
            \midrule
            \textbf{Total} & \textbf{365{,}427} & \textbf{100\%} \\
            \bottomrule
        \end{tabular}
    \end{minipage}
\end{table}

The classes are balanced by volume (2.44~GB of human-written and 2.39~GB of AI-generated text) but not by number of samples, since human texts, especially news articles, are shorter on average, which results in more human samples.

The dataset was split 70/15/15 into training, validation and test sets,
respectively. Since many samples are blocks of the same document, the split was grouped by document identifier, so that no document appears in more than one subset, avoiding leakage. The dataset and the scripts used to build it are publicly available \cite{silva2026aidetx2dataset,Silva_AIDetx2_AI_Text_2026}. As LLMs evolve quickly, the dataset is a snapshot of February 2026, and results on newer generators should be interpreted with this in mind.

\subsection{Machine Learning}

After constructing the dataset, the next step is to evaluate machine learning
classifiers for the binary and LLM attribution tasks. Since classifiers
require numerical input, the text is first mapped into numerical features that
represent it, a process called feature extraction.

To define the feature set, we reviewed AI-text detection works that employ handcrafted features, looking for features that are relevant to the task and computationally lightweight. This resulted in an initial set of 41 features, which was reduced to 24 using permutation feature importance. The final set is presented in Table~\ref{tab:features}, divided into four groups: information theory and compression, lexical and vocabulary, structural, and readability. Compression-based features use Zstandard \cite{zstd}, and NCD and NCSD are computed against reference corpora kept separate from the training, validation and test sets. The attribution task uses 20 of the 24 features, since the four that compare a text with the human reference corpus do not apply.

In permutation feature importance, the values of each feature are randomly shuffled while the remaining features remain unchanged, and the resulting decrease in performance is used as the importance score of that feature. The process was repeated 10 times per feature, using the mean decrease as the final score, and was performed for all five classifiers on both tasks for the validation set. Features were removed when their importance was low and inconsistent across classifiers, rather than according to any single classifier's ranking. This process removed the following features: average word length, Zipf deviation, transition-phrase and hedge-word ratios, and all part-of-speech tag frequencies. Despite the low importance of some features across the evaluated classifiers, such as the readability features, they were kept because they add negligible overhead to the feature extraction pipeline.

\begin{table}[H]
    \centering
    \caption{Final feature set (24 features) by group.}
    \label{tab:features}
    \small
    \begin{tabular}{p{4.5cm}p{10cm}}
        \toprule
        \textbf{Group} & \textbf{Features} \\
        \midrule
        Information theory and compression (10) &
        Compression ratio, perplexity (compression-based approximation),
        Shannon entropy, entropy ratio, NCD and NCSD against human and AI
        reference corpora, and their differences \\
        \hdashline
        Lexical and vocabulary (8) &
        Lexical richness, lexical density, uncommon-word ratio, hapax ratio,
        vocabulary richness per 100 words, word and bigram repetition rate,
        burstiness \\
        \hdashline
        Structural (3) &
        Average sentence length, sentence-length variance, punctuation density \\
        \hdashline
        Readability (3) &
        Flesch Reading Ease, Gunning Fog, Simple Measure of Gobbledygook (SMOG) \\
        \bottomrule
    \end{tabular}
\end{table}

We selected five classifiers to cover different learning paradigms, allowing a
better assessment of which suits our tasks: Gaussian Naive Bayes (GNB)
\cite{naivebayes}, SVM \cite{svm}, $K$-Nearest Neighbors (KNN)
\cite{Cover1967NearestNP}, eXtreme Gradient Boosting (XGBoost) \cite{xgboost} and
Multi-Layer Perceptron (MLP) \cite{mlp}.

Features were standardized with a Z-score fitted only on the training set. All
classifiers were first trained with fixed default configurations and compared
on the validation set using F1-score and Macro F1-score for binary and multiclass attribution, respectively. The grid search with three-fold cross-validation was then applied only to the best-performing classifiers, and the selected models were evaluated on the test set. The main experiments used a fixed random seed (42), and stability was assessed with five different seeds to verify that the results do not depend on a particular initialization.

\subsection{Deep Learning}

In addition to the traditional machine learning classifiers, deep learning was
explored for both tasks, specifically the fine-tuned bert-base-uncased model \cite{bert}. Although deep learning models take the text directly as
input, it must still be tokenized, which was done with the WordPiece tokenizer
\cite{wordpiece}. The model limits its input to 512 tokens, while most samples in
the dataset are much longer (about 1{,}843 tokens on average), so keeping only
the first 512 tokens would discard over 60\% of each text, and stylistic
patterns may be spread throughout the document. The head+tail truncation
strategy \cite{sun2020finetuneberttextclassification} was therefore adopted, keeping the first 256 and the last 253 tokens, separated by the special tokens required by BERT. Shorter documents are kept in full and padded.

The pre-trained BERT encoder is followed by a custom classification head applied to the 768-dimensional final representation of the [CLS] token:
dropout layer with a rate of 0.3, a fully connected layer reducing the dimension to 256, ReLU activation function, dropout layer with a rate of 0.1 and a final linear layer. The output is a single logit with a sigmoid for binary detection, and five logits with a softmax for LLM attribution.

Both models were fine-tuned with the AdamW optimizer \cite{adamw} (learning rate $2\times10^{-5}$, weight decay 0.01), a linear warm-up over the first 10\% of steps followed by linear decay, and gradient clipping at 1.0. Binary cross-entropy with logits was used for detection and cross-entropy for attribution. Training ran for at most 10 epochs, with early stopping after three epochs without improvement in the validation F1-score (macro F1-score for attribution), keeping the checkpoint of the best epoch. For the binary task, the decision threshold was tuned on the validation set. Experiments were run on a single NVIDIA RTX A6000 GPU (48~GB), with seed 42 for the main results and three seeds (42, 123 and 2024) to assess stability.

\subsection{Local Analysis with Sliding Window}
\label{subsec:meth_window}

To detect hybrid texts, a sliding window divides the given text into fixed-size chunks, each classified independently, which allows local changes in writing style to be captured that a document-level prediction would miss. Overlapping windows were used, with a stride smaller than the window size, instead of sequential windows. Transitions between human-written and AI-generated content can occur at arbitrary positions, and overlap ensures that text near a boundary appears in more than one window instead of having its context split between independent blocks. 

Each window receives its own prediction, and these are aggregated into a document-level prediction, with majority vote, while the individual predictions are kept to localize regions of AI-generated content: a change in the predicted class between consecutive windows indicates a possible transition. Window size involves a trade-off, since smaller windows localize changes more precisely but contain less context, while larger ones give more stable predictions at the cost of granularity. The window size and stride were selected experimentally, as described in Section~\ref{subsec:window_experiments}.

\section{Results}
\label{sec:results}

\subsection{Machine Learning Results}

All selected classifiers were compared on the binary and LLM attribution tasks. The AI-generated text is the positive class in binary detection. Table~\ref{tab:ml_results} shows the metrics obtained for both tasks.

\begin{table}[H]
    \centering
    \caption{Test-set performance of the five machine learning classifiers for binary AI-text detection and LLM attribution (attribution metrics are macro-averaged over the five LLMs, except accuracy). Classifiers are ordered by overall performance and the best value in each column is in bold. Results refer to text blocks of about 1{,}000 words.}
    \label{tab:ml_results}
    \resizebox{\textwidth}{!}{%
    \begin{tabular}{lcccccccccc}
        \toprule
        & \multicolumn{6}{c}{\textbf{Binary}} & \multicolumn{4}{c}{\textbf{Attribution}} \\
        \cmidrule(lr){2-7}\cmidrule(lr){8-11}
        \textbf{Classifier} & F1 & Acc. & Prec. & Rec. & AUROC & AUPRC & Macro F1 & Acc. & Prec. & Rec. \\
        \midrule
        MLP     & 0.9310 & \textbf{0.9312} & 0.9311 & 0.9310 & \textbf{0.9312} & \textbf{0.9312} & \textbf{0.9273} & \textbf{0.9291} & \textbf{0.9291} & \textbf{0.9257} \\
        XGBoost & \textbf{0.9312} & 0.9309 & \textbf{0.9312} &  \textbf{0.9312} & 0.9310 & 0.9310 & 0.9190 & 0.9206 & 0.9187 & 0.9197 \\
        KNN     & 0.8941 & 0.8953 & 0.8941 & 0.8941 & 0.8987 & 0.8978 & 0.8742 & 0.8762 & 0.8776 & 0.8725 \\
        SVM     & 0.8652 & 0.8832 & 0.8940 & 0.8383 & 0.8983 & 0.8976 & 0.7894 & 0.7975 & 0.7938 & 0.7890 \\
        GNB     & 0.8145 & 0.8320 & 0.8270 & 0.8023 & 0.8671 & 0.8681 & 0.5810 & 0.5955 & 0.6462 & 0.5719 \\
        \bottomrule
    \end{tabular}}
\end{table}

For binary detection, MLP and XGBoost performed almost identically, with F1-scores of 0.9310 and 0.9312, respectively, followed by KNN (0.8941), SVM (0.8652) and GNB (0.8145). Precision and recall follow the same pattern: MLP and XGBoost reach very close values, KNN 0.8941 on both, while SVM has the largest imbalance, with a precision of 0.8940 but a recall of 0.8383, suggesting that many AI-generated texts were classified as human-written. The ranking is similar for Area Under the Receiver Operating Characteristic
Curve (AUROC) and AUPRC, so it does not depend on the classification threshold. The lower performance of GNB and SVM may be related to the feature independence assumption of GNB and the linear decision boundary of SVM.

For LLM attribution, the differences between classifiers are larger. MLP was the best, with a Macro F1-score of 0.9273, followed by XGBoost with 0.9190 and KNN with 0.8742, while SVM obtained 0.7894 and GNB only 0.5810, struggling to separate the five LLMs. Precision and recall follow the same ranking and are close to each other for MLP, XGBoost, KNN and SVM, indicating no strong overall tendency to over-predict or under-predict. GNB is the exception, with a macro recall of 0.5719, below its
macro precision of 0.6462.

Overall, MLP and XGBoost were the strongest classifiers in both tasks, with
nearly identical results in binary detection. For attribution, the MLP had slightly higher performance than the XGBoost, and a wider gap exists to the remaining classifiers. This suggests that the relation between the features and the classes is non-linear and involves interactions between features, which favors the more flexible models over the linear and independence-based ones.

After the initial comparison, MLP and XGBoost were selected for hyperparameter
tuning in the binary task, as their performance was very close, and MLP for
attribution, as it had the best results. Tuning did not bring meaningful improvements over the default configurations. MLP was selected as the final classifier for both tasks. Its final results are presented in Table~\ref{tab:ml_final}.

\begin{table}[!ht]
    \centering
    \caption{Final performance of the MLP classifier on both tasks. Attribution metrics are macro-averaged over the five LLMs, except accuracy and weighted F1. Results refer to text blocks of about 1{,}000 words.}
    \label{tab:ml_final}
    \small
    \begin{tabular}{lcc}
        \toprule
        \textbf{Metric} & \textbf{Binary} & \textbf{Attribution} \\
        \midrule
        Validation F1 / macro F1 & 0.9310 & 0.9255 \\
        Test F1 / macro F1       & 0.9310 & 0.9273 \\
        Test accuracy            & 0.9312 & 0.9291 \\
        Precision                & 0.9311 & 0.9291 \\
        Recall                   & 0.9310 & 0.9257 \\
        Weighted F1              & --     & 0.9290 \\
        AUROC                    & 0.9312 & 0.9238 \\
        AUPRC                    & 0.9312 & 0.9069 \\
        \bottomrule
    \end{tabular}
\end{table}

To check that the results do not depend on a particular initialization, the machine learning classifiers were retrained and evaluated with five random seeds: 42, 123, 2024, 7 and 99. The standard deviations were at most 0.0023 (SVM) in binary detection, with an average of about 0.0007, and at most 0.0024 (GNB) in attribution, with an average of about 0.0009. These differences are small, so the rankings reported above are stable across different seeds.

While obtaining the final feature set through permutation importance, we observed that when one feature was removed, a feature of a similar nature often took over its importance. This suggests that some features carry overlapping information, which can hide the value of each one individually. To analyze the features by their characteristics instead, permutation importance was also applied to feature groups. 

\begin{figure}[H]
    \centering
    \begin{subfigure}[b]{0.40\textwidth}
        \centering
        \includegraphics[width=\linewidth]{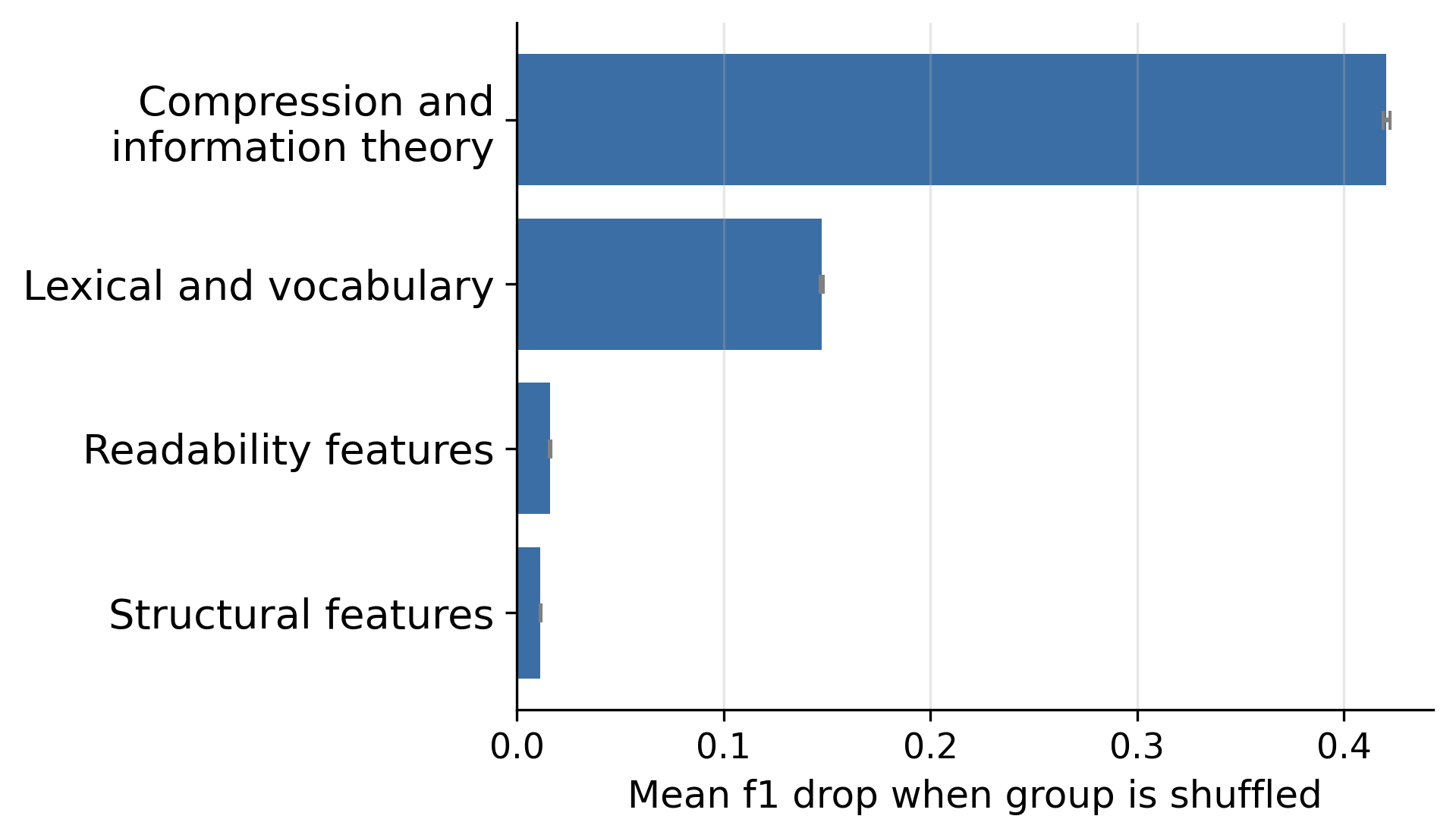}
        \caption{Grouped permutation feature importance for the final binary classification model}
        \label{fig:perm_group_binary}
    \end{subfigure}
    \hfill
    \begin{subfigure}[b]{0.40\textwidth}
        \centering
        \includegraphics[width=\linewidth]{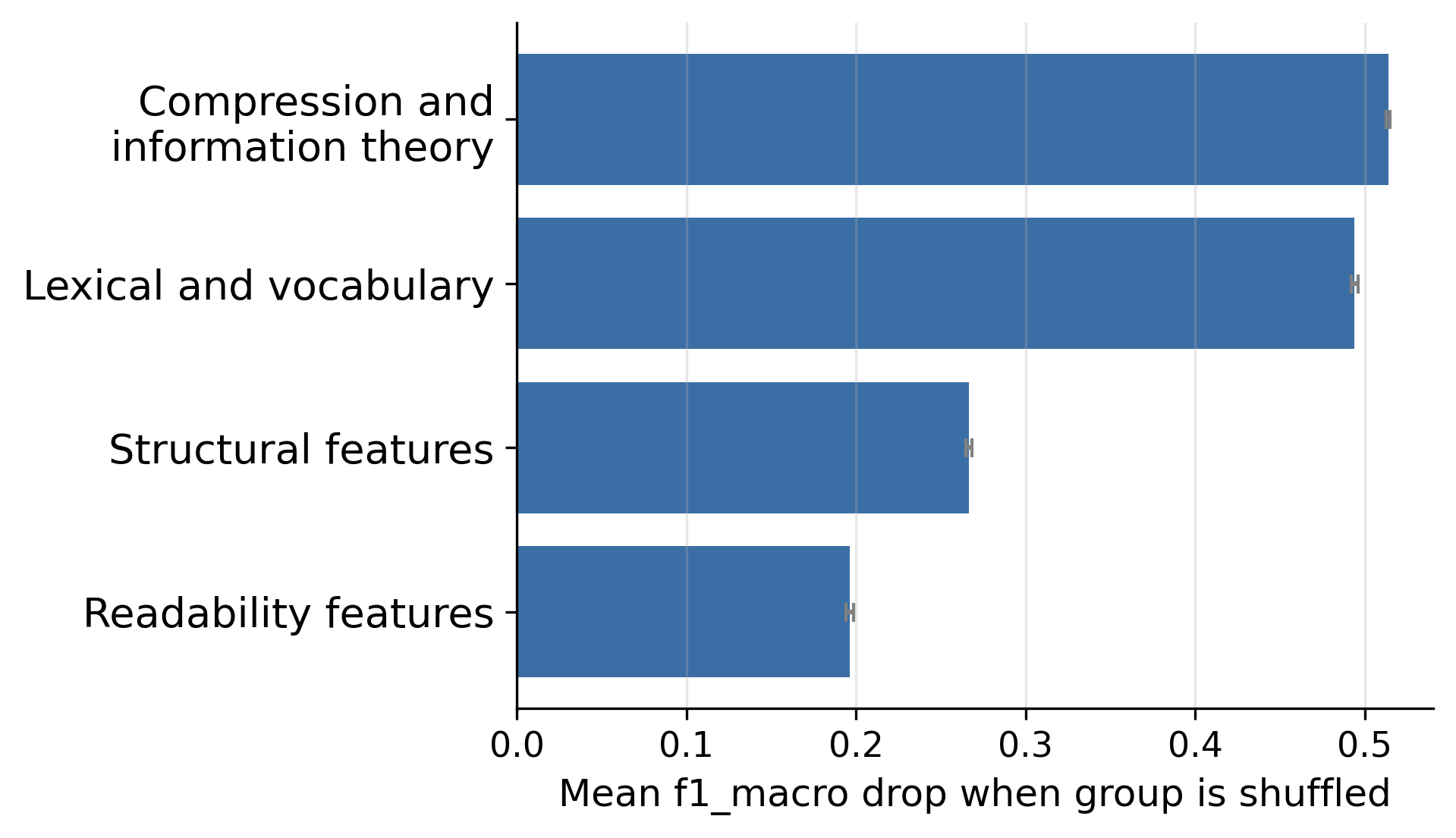}
        \caption{Grouped permutation feature importance for the final multiclass classification model}
        \label{fig:perm_group_multiclass}
    \end{subfigure}

    \caption{Grouped permutation feature importance of the final models for the binary and multiclass classification tasks.}
    \label{fig:permutation_group}
\end{figure}

In the final models, ncd\_ai was the most important feature in both tasks, followed by ncd\_diff in binary detection and by lexical features such as lexical\_richness and uncommon\_word\_ratio in attribution. Figure~\ref{fig:permutation_group} shows the grouped importance for the final models for the validation set. For binary detection, compression-based features dominate, with a drop in F1-score about three times larger than that of lexical features, and structural and readability features contribute almost nothing. For attribution, the gap between compression and lexical features is much smaller, and structural and readability features matter more, so the evidence is spread more evenly across groups.

\subsection{Deep Learning Results}

Following the experiments with traditional machine learning classifiers, a deep learning approach was evaluated to assess its ability to learn relevant patterns directly from the input text. The employed BERT-based model was fine-tuned for both binary AI-text detection and LLM attribution tasks.

\begin{table}[H]
    \centering
    \caption{Performance of the fine-tuned BERT model on the validation and test sets, for binary AI-text detection (a) and multiclass LLM attribution (b). Attribution metrics are macro-averaged over the five LLMs, except accuracy and weighted F1. The decision threshold for the binary task was tuned on the validation set.}
    \label{tab:dl_results}

    \begin{subtable}{\textwidth}
        \centering
        \caption{Binary AI-text detection. Results refer to text blocks of about 1{,}000 words.}
        \label{tab:dl_binary_results}
        \begin{tabular}{lccccccc}
            \toprule
            \textbf{Model} & \textbf{Val F1} & \textbf{Test F1} & \textbf{Test Acc.} &
            \textbf{AUROC} & \textbf{AUPRC} & \textbf{Precision} & \textbf{Recall} \\
            \midrule
            BERT & 0.950 & 0.946 & 0.949 & 0.949 & 0.948 & 0.945 & 0.946 \\
            \bottomrule
        \end{tabular}
    \end{subtable}

    \vspace{0.1cm}

    \begin{subtable}{\textwidth}
        \centering
        \caption{Multiclass LLM attribution performance. Precision, Recall, Test F1, Accuracy, AUROC, and AUPRC are macro-averaged, while Validation F1, and Weighted F1 are reported separately. Results refer to text blocks of about 1{,}000 words.}
        \label{tab:dl_multiclass_results}
        \begin{tabular}{lcccccccc}
            \toprule
            \textbf{Model} & \textbf{Val F1} & \textbf{Test Acc.} & \textbf{Precision} &
            \textbf{Recall} & \textbf{F1} & \textbf{Weighted F1} & \textbf{AUROC} & \textbf{AUPRC} \\
            \midrule
            BERT & 0.932 & 0.928 & 0.929 & 0.925 & 0.928 & 0.930 & 0.927 & 0.929 \\
            \bottomrule
        \end{tabular}
    \end{subtable}
\end{table}

Table~\ref{tab:dl_results} presents the results of the BERT-based model for both
tasks. In the binary task, the model achieved strong performance, with a test
F1-score of 0.946 and an accuracy of 0.949. Precision (0.945) and recall (0.946) are close, and the validation and test F1-scores are similar (0.950 and 0.946), indicating that performance carries over from validation to test. AUROC (0.949) and AUPRC
(0.948) confirm good separability between human-written and AI-generated text
independently of the decision threshold.

In the attribution task, the model reached a macro F1-score of 0.928 and an accuracy of 0.928, with macro precision and recall of 0.929 and 0.925. The close macro and weighted F1-scores (0.928 and 0.930) indicate consistent performance across the five LLMs, and the per-class AUROC and AUPRC are similarly uniform. The most difficult class was Llama, with a recall of 84.7\%, mostly confused with DeepSeek (10.1\%) and Mistral Nemo (4.8\%), while gpt-oss (96.3\%) and Mistral 7B (95.7\%) were the easiest to
identify.

As for the machine learning classifiers, the BERT model was retrained with three random seeds (42, 123 and 2024). The standard deviations were at most 0.0003 in binary detection, with an average of about 0.0002, and at most 0.0002 in attribution, with an average of about 0.00015. These values are very small, so the results above do not depend on a particular initialization.

\subsection{Sliding Window Experiments}
\label{subsec:window_experiments}

\subsubsection{Window Selection}

As described in Section~\ref{subsec:meth_window}, two sliding-window strategies were considered: sequential and overlapping. To assess their effect on classification performance, both were evaluated for the two tasks with the machine learning models, using a fixed window size of 200 words and a 50\% stride for the overlapping strategy. Table~\ref{tab:block_strategy_comparison} presents the accuracy and F1-score for both tasks at block and document levels.

\begin{table}[!ht]
    \centering
    \caption{Sequential and 50\% overlapping windows (200 words) for the ML
    models, at block and document level.}
    \label{tab:block_strategy_comparison}
    \begin{tabular}{llrcccc}
        \toprule
        \textbf{Task} & \textbf{Strategy} & \textbf{Blocks} &
        \textbf{Block Acc.} & \textbf{Block F1} &
        \textbf{Doc. Acc.} & \textbf{Doc. F1} \\
        \midrule
        Binary & Sequential   & 491{,}365 & 0.888 & 0.882 & 0.897 & 0.897 \\
               & 50\% overlap & 856{,}836 & 0.887 & 0.880 & 0.896 & 0.897 \\
        \midrule
        Attribution & Sequential   & 227{,}531 & 0.336 & 0.287 & 0.389 & 0.332 \\
                    & 50\% overlap & 427{,}880 & 0.332 & 0.282 & 0.394 & 0.337 \\
        \bottomrule
    \end{tabular}
\end{table}

In the binary task, the overlapping strategy produced approximately 1.7 times more blocks than the sequential strategy for the same amount of texts. Despite this increase, classification performance remained practically unchanged, with differences of up to 0.002 in both accuracy and F1-score at the block and document levels. 
The sequential strategy achieved slightly higher values across most reported metrics, besides document-level f1-score, in which they are equal, although the differences are negligible.

In the LLM attribution task, the overlapping strategy generates approximately 1.88 times more blocks than the sequential strategy, but achieves slightly lower performance at block level and slightly higher performance at document level. Similarly to the binary task, the performance difference between the two strategies is negligible. The accuracy and Macro F1-score are much lower compared with the binary task because LLM attribution needs more context (larger windows) for a reliable prediction, as will be seen in Section~\ref{subsubsec:window_size}, but this does not affect the comparison between strategies.

Since both strategies performed very similarly in both tasks, the overlapping window was selected, although it requires a higher computational cost, as it generates a larger number of blocks per document, but this overhead was manageable within the scope of this work. It also covers the text around block boundaries more fully, which could be beneficial for detecting hybrid text.

\subsubsection{Window Size Experiment}
\label{subsubsec:window_size}

\begin{figure}[t]
    \centering
    \begin{subfigure}[t]{0.48\textwidth}
        \centering
        \includegraphics[width=\linewidth]{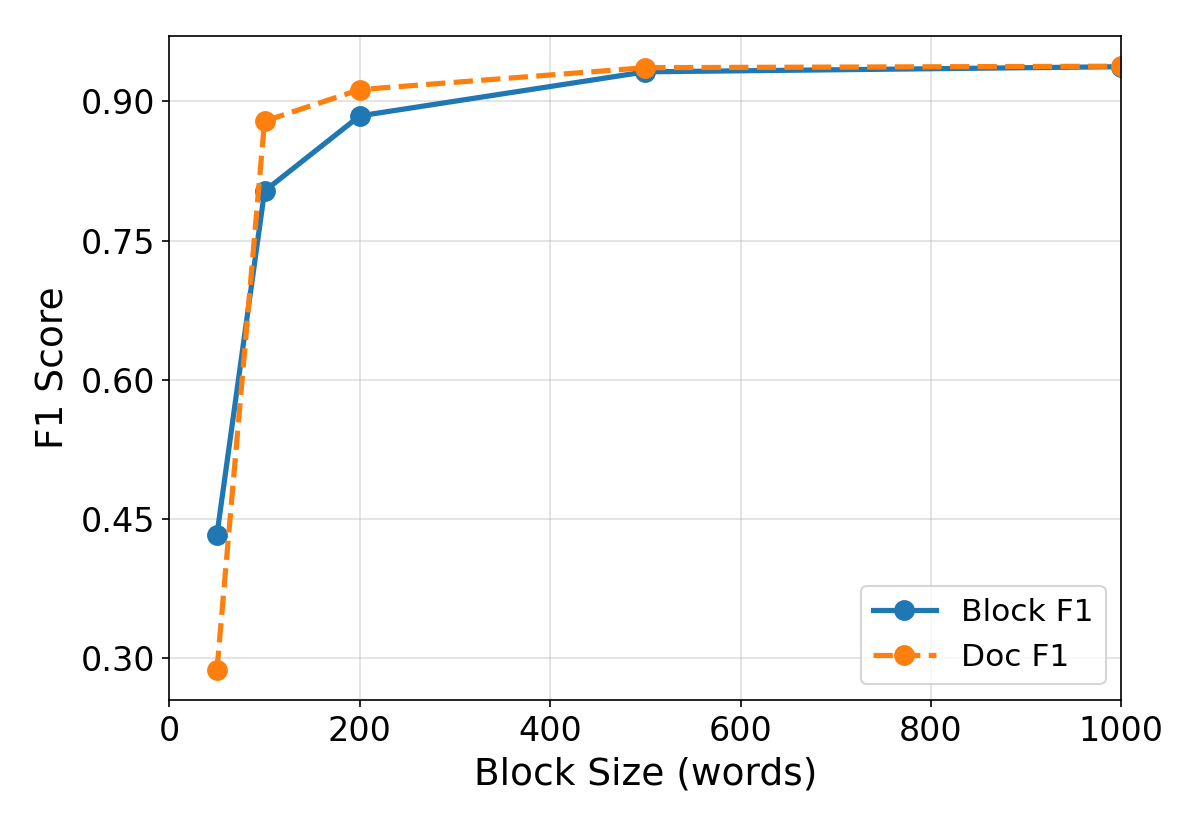}
        \caption{ML, binary (F1-score)}
        \label{fig:blocks_ml_binary}
    \end{subfigure}
    \hfill
    \begin{subfigure}[t]{0.48\textwidth}
        \centering
        \includegraphics[width=\linewidth]{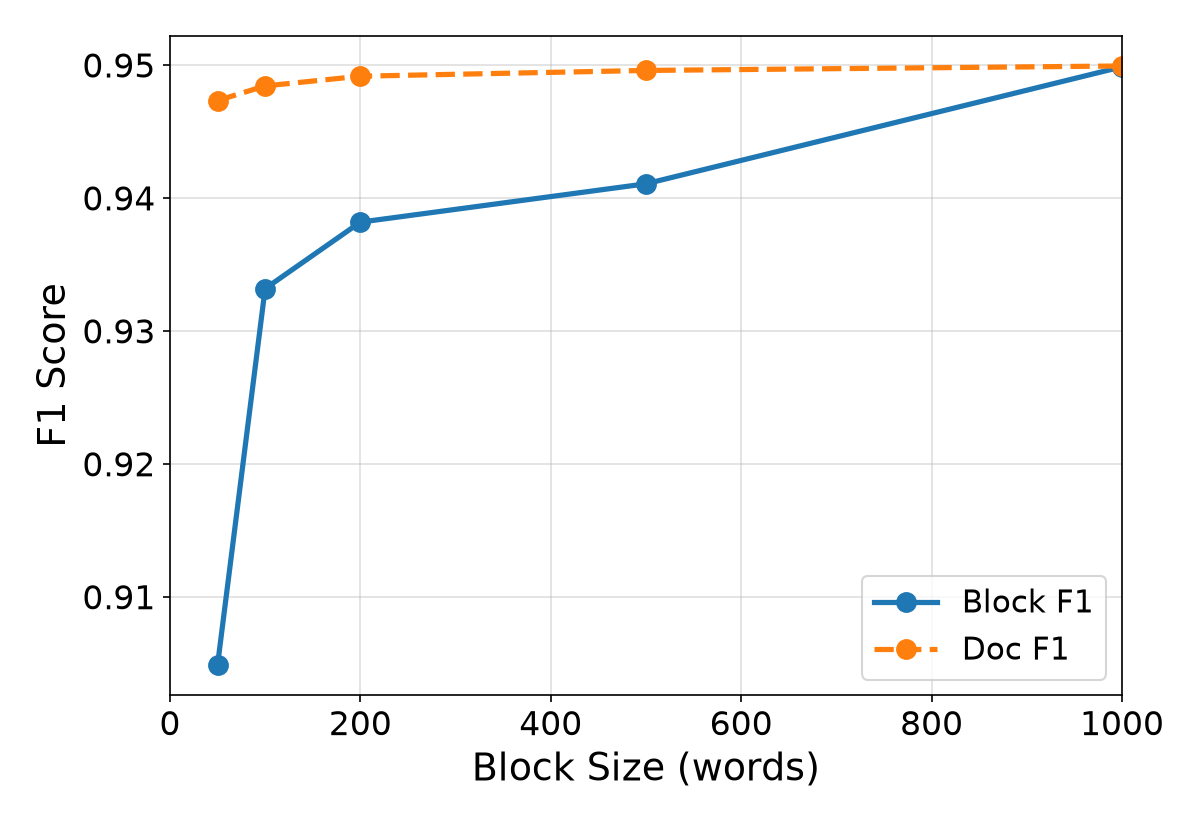}
        \caption{DL, binary (F1-score)}
        \label{fig:blocks_dl_binary}
    \end{subfigure}

    \vspace{0.5em}

    \begin{subfigure}[t]{0.48\textwidth}
        \centering
        \includegraphics[width=\linewidth]{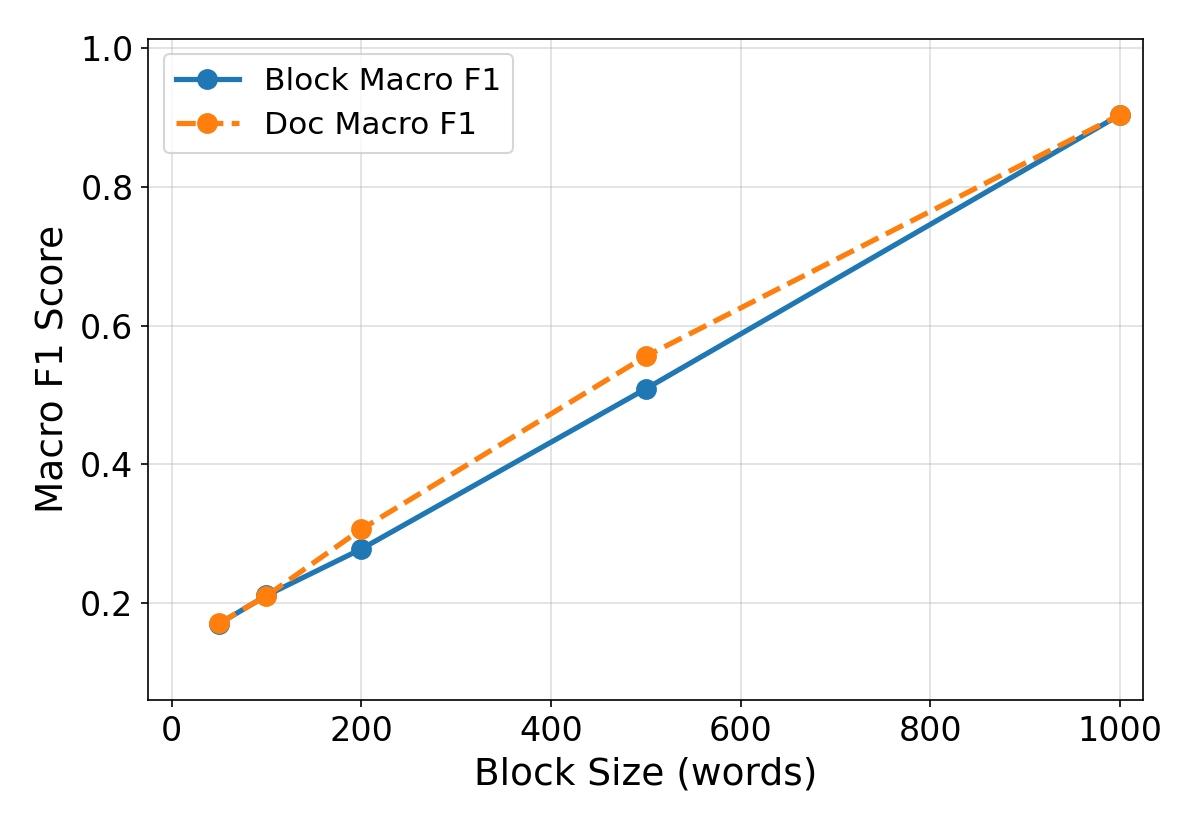}
        \caption{ML, attribution (macro F1-score)}
        \label{fig:blocks_ml_multiclass}
    \end{subfigure}
    \hfill
    \begin{subfigure}[t]{0.48\textwidth}
        \centering
        \includegraphics[width=\linewidth]{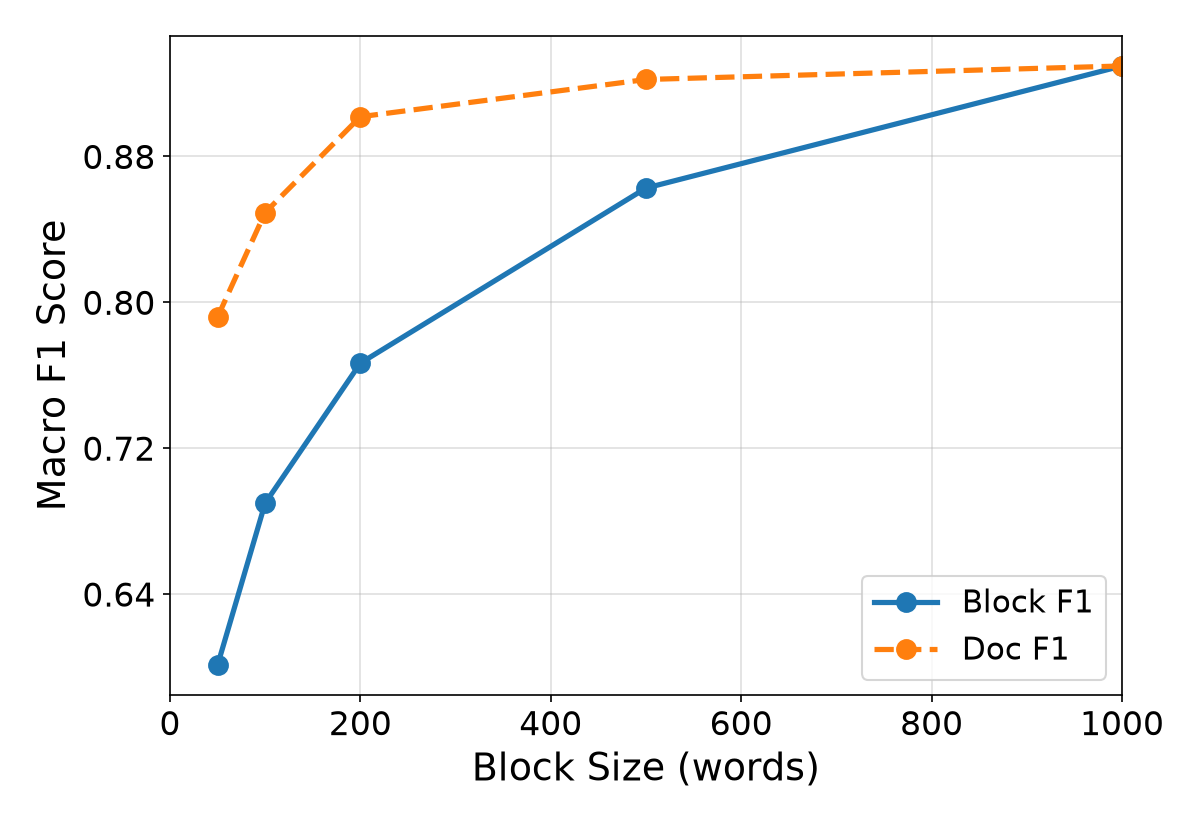}
        \caption{DL, attribution (macro F1-score)}
        \label{fig:blocks_dl_multiclass}
    \end{subfigure}
    \caption{Performance against window size, at block and document level, for
    the ML and DL models in binary detection (top) and LLM attribution
    (bottom).}
    \label{fig:window_size}
\end{figure}

Window size involves a trade-off between localization granularity and prediction confidence. The test portion of the dataset was divided into blocks using overlapping windows with a 50\% stride, so that the effect of the window size can be assessed independently of the training and validation data. Several window sizes were evaluated including 50, 100, 200, 500 and 1{,}000 words full text, for both machine learning and deep learning models. The results are presented in Figure~\ref{fig:window_size}

For binary detection, performance improves as the window size increases until it stabilizes. The machine learning model goes from an accuracy of 0.66 and F1-score of 0.43 at 50 words to values slightly above 0.90 at 500 words, and then improves slowly towards the full-text performance, with both classes above 0.90 F1-score from that point on. The deep learning model is much less sensitive to window size: its accuracy rises from 0.903 at 50 words to 0.938 at 200 words and then grows gradually. Document-level results follow the same trend, since aggregating the blocks smooths individual errors.

LLM attribution needs considerably more context. The machine learning model has an accuracy of only 0.20 at 50 words, and reaches only about 0.47 at 500 words, a size that is already half of the full text. The deep learning model reaches a macro F1-score of 0.77 at 200 words and 0.87 at 500 words, so it needs much less context than the machine learning model. In both tasks, performance increases with window size, but attribution requires larger windows than binary detection, and deep learning needs less context than machine learning to reach acceptable performance.

After evaluating the effect of different window sizes, a second experiment was conducted to
assess the impact of the stride on the machine learning models classification performance. The window size was fixed at 200 words and tested ratios of 0.1, 0.25, 0.5 and 0.75 (the two smallest
ratios used a subset of document, due to their computational cost). For both tasks, smaller strides produce many more blocks per document, which raises computational cost, while the effect on performance is small: in the binary task accuracy decreases as the stride grows, and F1-score peaks at 0.25, while in attribution the differences are negligible.

Based on both experiments, windows of 400 words with a 50\% stride were selected for the tools, a size between the 200 and 500 words evaluated, with both window and stride being chosen as a compromise between performance, granularity and the number of blocks generated. This is enough for binary detection and deep learning LLM attribution, but machine learning attribution remains weak at this size, and longer texts are needed for reliable LLM attribution with the machine learning model.

\subsection{Machine Learning vs Deep Learning}

\subsubsection{Performance Comparison}

The previous sections evaluated each approach separately. This section
compares the final MLP and BERT models on the same test data, considering not
only predictive performance but also computational cost, which is a key
requirement for a lightweight tool. All metrics considered in this comparison are present in Table~\ref{tab:ml_vs_dl}.

\begin{table}[!ht]
    \centering
    \caption{Classification performance and computational cost of the final MLP and BERT models for binary detection and LLM attribution (macro-averaged for attribution). Bold marks the best performance value. Inference time, throughput and memory were measured on CPU only; for the MLP they refer to the classifier and exclude feature extraction, while for BERT they include tokenization. Results refer to text blocks of about 1{,}000 words. Bold marks the best performance value}
    \label{tab:ml_vs_dl}
    \begin{tabular}{lcccc}
        \toprule
        & \multicolumn{2}{c}{\textbf{Binary}} & \multicolumn{2}{c}{\textbf{Attribution}} \\
        \cmidrule(lr){2-3}\cmidrule(lr){4-5}
        \textbf{Metric} & MLP & BERT & MLP & BERT \\
        \midrule
        F1 / macro F1          & 0.931 & \textbf{0.946} & 0.927 & \textbf{0.928} \\
        Accuracy               & 0.931 & \textbf{0.949} & \textbf{0.929} & 0.928 \\
        Precision              & 0.931 & \textbf{0.945} & \textbf{0.929} & \textbf{0.929} \\
        Recall                 & 0.931 & \textbf{0.946} & \textbf{0.926} & 0.925 \\
        \midrule
        Parameters             & 11.5K  & 109.7M & 11.3K  & 109.7M \\
        Model size (MB)        & 0.37   & 429.15 & 0.36   & 429.21 \\
        Training time (min)    & 19.77  & 539.7  & 19.62  & 350.24 \\
        Classifier inference (ms/sample)  & 0.87   & 237.66 & 0.885  & 248.02 \\
        Throughput (samples/s) & 929.56 & 4.13   & 945.09 & 4.08 \\
        Peak memory (MB)       & 907.84 & 2372.21 & 619.47 & 1855.89 \\
        \bottomrule
    \end{tabular}
\end{table}

For binary detection, BERT achieved higher performance on all metrics, with differences of about 0.014 to 0.018. For LLM attribution, the two approaches performed very similarly: the MLP had a slightly higher accuracy and recall, while BERT had a slightly higher macro F1-score, and precision was close.

Computational cost, on the other hand, differs by orders of magnitude. All
models were evaluated with CPU-only inference (8 cores, 64~GB of memory), since
running without a GPU is a requirement for a lightweight tool, while BERT
training required an NVIDIA A6000 GPU. BERT has about 9{,}500 times more
parameters and a model over 1{,}100 times larger, needs about 270 times more
time per sample (roughly 4 samples per second against about 930), and uses 2.5
to 3 times more memory. The MLP timings exclude feature extraction, which adds a cost not measured here, although the feature extraction process for a single text is relatively fast, as all features are computational lightweight and so the MLP is expected to remain faster than BERT. Its training took 350 to 540 minutes on a GPU, against about 20 minutes on CPU for the MLP, although these times are not a like-for-like hardware comparison.

These results show a different trade-off in each task. In binary detection, the
better performance of BERT is accompanied by a much higher computational cost.
In LLM attribution, both approaches perform similarly, so the lighter MLP is preferable. The benefit of deep learning therefore depends on the task
and must be weighed against its higher computational cost.

\subsubsection{Hybrid Text Detection}

To evaluate the detection of hybrid texts, 20 new texts that were not part of the dataset were collected: ten human-written texts, taken from open-access books, scientific papers and news articles and verified not to be in the dataset, and ten AI-generated texts, two from each of five LLMs not used in dataset construction (Grok, Claude, DeepSeek-V4, Gemini and GPT-5.6 Luna). The AI texts were generated in October 2026 using the web interfaces of the versions available at that time. Hybrid documents were then created by modifying part of each text. In the human-written texts, selected portions were rewritten with ChatGPT 5.6 Luna, introducing AI-generated segments. In the AI-generated texts, selected portions were replaced with human-written content, either by manual rewriting or with the ZeroGPT humanization tool \cite{zerogpt_humanizer}. The location of the modified segments varied across documents. Each document was divided into overlapping blocks using the final sliding window configuration (400 words, 50\% stride), and each block was classified independently. Table~\ref{tab:human_ai_mixed_blocks} reports the number of correctly classified blocks, separately for blocks from unmodified parts of the texts (original human and original AI) and for the blocks of hybrid segments.\

\begin{table}[H]
    \centering
    \caption{Classification results for original and hybrid text blocks.}
    \label{tab:human_ai_mixed_blocks}
    \begin{tabular}{lcccc}
        \toprule
        \textbf{Model} &
        \textbf{Original Human} &
        \textbf{Original AI} &
        \shortstack{\textbf{Hybrid} \\ \textbf{AI Segments}} &
        \shortstack{\textbf{Hybrid} \\ \textbf{Human Segments}} \\
        \midrule
        ML & 68/72 & 32/88 & 8/29 & 12/32 \\
        DL & 70/72 & 57/88 & 13/29 & 21/32 \\
        \bottomrule
    \end{tabular}
\end{table}

Identifying the origin of individual blocks in hybrid texts proved challenging for both approaches. Unmodified human text was classified correctly almost always, whereas unmodified AI text was much harder. In the human texts containing AI segments, only 8 of 29 AI blocks were detected by the machine learning model and 13 of 29 by the deep learning model. In the AI texts containing human portions, 12 of 32 blocks were identified as human by the machine learning model and 21 of 32 by the deep learning model. Inspection showed that manually rewritten segments were generally identified as human-written, while some segments processed with the ZeroGPT humanizer were still classified as AI.

The deep learning model localized changes better than the machine learning model, in line with its stronger binary performance. Both were more successful at identifying human segments inside AI text than AI segments inside human text. Overall, the sliding window can reveal changes in text origin within a document, but its reliability depends on the underlying classifier and on the type of transition. As this experiment used only 20 documents, these results are exploratory and should not be used to draw firm conclusions.

\subsection{Detection Tools and System Integration}

\begin{figure}[H]
    \centering
    \includegraphics[width=\linewidth]{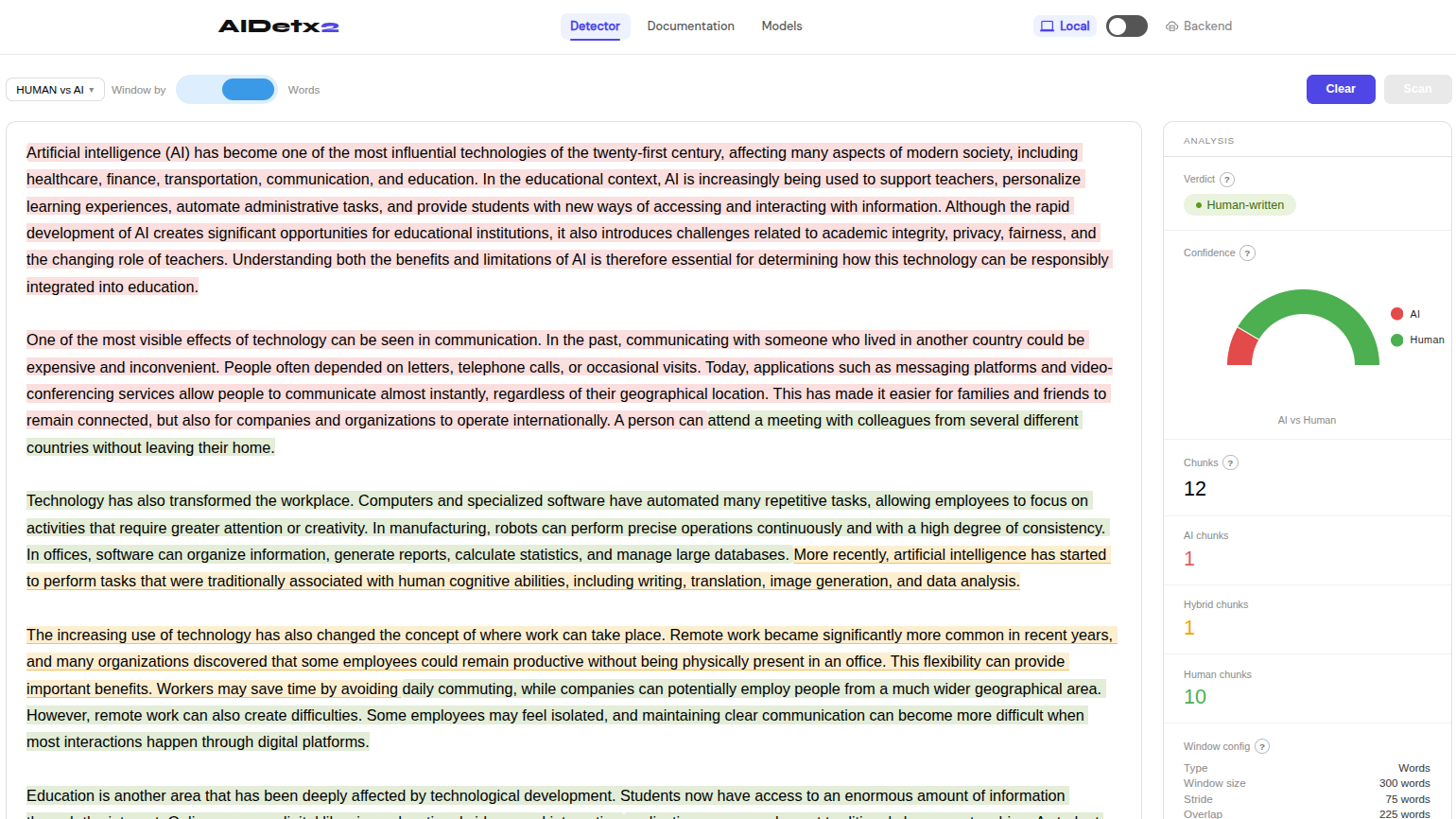}
    \caption{Main page of the AIDetx2 web application.}
    \label{fig:web_result}
\end{figure}

AIDetx2 is available through two open-source tools. The CLI targets researchers and advanced users. It supports binary detection, LLM attribution or both, with either machine learning or deep learning models, over text in various input formats, with configurable window size and stride and batch processing. It also allows model inspection, training new classifiers and using custom models, which enables experimentation. The web application targets a broader range of users and provides the same detection tasks through an interactive interface, presented in Figure~\ref{fig:web_result}. For each text block it shows the predicted class, the confidence and the feature values behind the prediction, which supports explainability at the feature level.

The web application supports two execution modes. In the client-side mode, the machine learning models and feature extraction run entirely in the user's browser through WebAssembly. Alternatively, a FastAPI-based backend executes the detection pipeline and also supports the deep learning models. Due to the limitations of free hosting tiers, the public deployment currently provides only the machine learning models. 

The client-side implementation required feature extraction to be reimplemented in TypeScript. Although slight differences between the compression libraries result in variations in some feature values, evaluation showed strong agreement between the predictions of both implementations. They produced identical final predictions for 19 of 20 texts in binary detection and 9 of 10 texts in LLM attribution, with mean confidence differences of approximately 11 and 13 percentage points, respectively.

Compared with existing commercial detectors, which are typically proprietary and operate on remote servers, AIDetx2 is open source and can be run locally. To the best of our knowledge, none of the reviewed tools combines binary detection, LLM attribution, and hybrid-text detection with feature-level explanations, while also allowing users to train or customize the models. Furthermore, although several tools provide confidence scores and highlighted text segments, the reviewed tools do not explain the characteristics that distinguish human-written from AI-generated text. AIDetx2 addresses these limitations by bringing together multiple detection tasks, model customization, and feature-level explainability within a single platform. The web application is freely available at \cite{aidetx2website}.


\section{Conclusion}
\label{sec:conclusion}

The rapid evolution of LLMs has made it increasingly difficult to distinguish
AI-generated from human-written text. Beyond its practical purpose, AI-text
detection raises broader questions about human writing: examining which
features separate the two, and how much each contributes, may reveal
characteristics of human expression and how writing practices evolve as LLMs
become more integrated into them.

This work presented AIDetx2, a framework combining lightweight machine learning models over handcrafted features with a fine-tuned BERT model for binary detection, LLM attribution and hybrid-text localization. BERT was better for binary detection at a much higher computational cost, while both approaches performed similarly in attribution, so the machine learning models were favored for their low cost and explainability, since the contribution of individual features can be examined. In our dataset, compression-based and lexical features were the main cues separating human from AI text. The sliding window revealed changes of origin within documents, with reliability depending on the classifier and the type of transition.

The main limitations concern the data and the evaluation. Human and AI texts
differ in era, so the models may partly capture era in addition to authorship,
and the AI texts come from only five open-weight English-language LLMs, which may not represent the generation outputs of newer LLMs. Future work includes expanding the dataset with newer and proprietary LLMs and more human text, and making the deep learning models available in the web application.







\bibliographystyle{abbrv}

\bibliography{references.bib}


\end{document}